\PassOptionsToPackage{table}{xcolor}
\documentclass{article} 
\usepackage{iclr2027_conference,times}
\usepackage{iftex}\ifXeTeX\usepackage{fontspec}\fi

\usepackage{amsmath,amsfonts,bm}

\def\eqref#1{equation~\ref{#1}}

\def\1{\bm{1}}

\DeclareMathAlphabet{\mathsfit}{\encodingdefault}{\sfdefault}{m}{sl}
\SetMathAlphabet{\mathsfit}{bold}{\encodingdefault}{\sfdefault}{bx}{n}

\usepackage[hidelinks]{hyperref}
\usepackage{url}
\usepackage{xspace}
\usepackage{amsmath}
\usepackage{amssymb}
\usepackage[table]{xcolor}
\usepackage{booktabs}
\usepackage{graphicx}
\usepackage{subcaption}

\usepackage[table]{xcolor}
\usepackage{array,tabularx}
\usepackage{siunitx}
\usepackage{tikz}
\usepackage{ragged2e}
\usepackage{multirow}
\usepackage{makecell}
\usepackage{placeins}

\usepackage{amsthm}

\usepackage{algorithm}
\usepackage{algpseudocode}

\definecolor{ink}{HTML}{18212F}
\definecolor{subtle}{HTML}{64748B}
\definecolor{rgGray}{HTML}{7C8798}
\definecolor{rgText}{HTML}{374151}
\definecolor{egBlue}{HTML}{2563A6}
\definecolor{maskOrange}{HTML}{B45309}
\definecolor{maskTint}{HTML}{FFF8EF}
\definecolor{partialTint}{HTML}{FFFBEA}
\definecolor{genTeal}{HTML}{0F766E}
\definecolor{genTint}{HTML}{EFFBF8}
\definecolor{noteTint}{HTML}{F8FAFC}
\definecolor{barTrack}{HTML}{D8DEE8}
\definecolor{barZero}{HTML}{94A3B8}
\definecolor{mgText}{HTML}{111111}

\definecolor{headNavy}{HTML}{1E2F5F}
\definecolor{ownBlue}{HTML}{223E99}
\definecolor{swapRed}{HTML}{B33632}
\definecolor{deltaRed}{HTML}{B33632}
\definecolor{revPurple}{HTML}{5B2C88}
\definecolor{neiPurple}{HTML}{4B2F8F}

\definecolor{lineGray}{HTML}{7E8AA2}
\definecolor{softGray}{HTML}{F3F4F7}
\definecolor{softBlue}{HTML}{EEF3FB}
\definecolor{softRed}{HTML}{F8EBEC}
\definecolor{softPurple}{HTML}{F2EEFA}
\definecolor{softGreen}{HTML}{EEF7F1}
\definecolor{softNote}{HTML}{F5F6F8}

\definecolor{sectionBlue}{HTML}{2C5AA0}
\definecolor{sectionGreen}{HTML}{1E8A5B}
\definecolor{sectionGray}{HTML}{6F7785}
\definecolor{drefGreen}{HTML}{3F8F68}
\definecolor{drefGray}{HTML}{747B86}

\definecolor{jevNavy}{HTML}{17365D}
\definecolor{jevRed}{HTML}{8B1E1E}
\definecolor{jevOrange}{HTML}{8A3F08}
\definecolor{jevPurple}{HTML}{25206F}
\definecolor{jevGreen}{HTML}{184D2B}

\definecolor{jevHeadBlue}{HTML}{E7F2FA}
\definecolor{jevHeadRed}{HTML}{FBEAEA}
\definecolor{jevHeadOrange}{HTML}{FBF0DF}
\definecolor{jevHeadPurple}{HTML}{ECEAFA}

\definecolor{jevRef}{HTML}{ECEFF3}
\definecolor{jevExternal}{HTML}{E7F3FB}
\definecolor{jevRepair}{HTML}{E8F4EC}

\definecolor{jevBestBlue}{HTML}{E3F1FB}
\definecolor{jevBestRed}{HTML}{FBE7E7}
\definecolor{jevBestOrange}{HTML}{FBEEDC}
\definecolor{jevBestPurple}{HTML}{ECEAFB}
\definecolor{jevDrefOwn}{HTML}{EEF7EF}

\newcommand{\masktag}[1]{\textcolor{maskOrange}{\textsc{#1}}}
\newcommand{\gentag}[1]{\textcolor{genTeal}{\textsc{#1}}}

\newcommand{\grouphead}[3]{%
  \addlinespace[2.5pt]
  \multicolumn{5}{@{}l}{%
    \textcolor{#1}{\rule{1.15ex}{1.15ex}}\hspace{0.55em}%
    \textbf{#2}\hspace{0.55em}\textcolor{subtle}{#3}}\\[-0.2ex]
  \addlinespace[1.4pt]
}

\newcommand{\gm}{\textsc{GainMasque}\xspace}
\newcommand{\dref}{\textsc{DREF}\xspace}

\newcommand{\RG}{\ensuremath{\mathrm{RG}}\xspace}
\newcommand{\EG}{\ensuremath{\mathrm{EG}}\xspace}
\newcommand{\MG}{\ensuremath{\mathrm{MG}}\xspace}

\title{GainMasque: Auditing Masked Retrieval \\ Gains and Repairing Evidence Integration}

\author{
Zhongxing Zhang$^{*}$,
Emily K. Vraga,
Jisu Huh,
Jaideep Srivastava$^{*}$\\
University of Minnesota, Twin Cities\\
{\tt\small \{zhan8889, ekvraga, jhuh, srivasta\}@umn.edu}
}

\iclrfinalcopy
\begin{document}
\maketitle
\lhead{}\renewcommand{\headrulewidth}{0pt}

\begin{abstract}
Incorrect information can undermine content quality, veracity, and integrity, and these challenges are amplified when such information is shared within multimodal information streams. Retrieval-augmented detection methods usually incorporate external evidence to improve predictions, but retrieval gains can mask whether model predictions depend on the retrieved evidence. To solve this issue, we propose GainMasque, an auditing and repair framework that disentangles retrieval gain from genuine evidence gain. First, GainMasque audits retrieval by comparing predictions with original and controlled evidence swaps, uncovering when retrieval gains remain without claim-conditioned evidence use. Then, we delineate systematic sources of masked retrieval gain, including retrieval and fusion mechanisms that rely on dataset, source, or label-correlated signals rather than evidence. To address these failures, we further introduce Decoupled Residual Evidence Fusion (DREF), which freezes the content model, corrects test-time shifts in the evidence score through bias alignment, and controls the evidence contribution using relevance- and agreement-based trust. GainMasque is backbone-agnostic and can be applied across multiple multimodal encoders and retrieval settings. Experimental results across diverse datasets and vision-language models show that retrieval gain often does not imply evidence gain, while DREF yields evidence gain with claim-conditioned scorers and bounds losses under noisy or corrupted retrieval. Together, GainMasque provides a systematic framework for auditing what drives retrieval gains and repairing how retrieval evidence shapes predictions.
\end{abstract}

\section{Introduction}\label{sec:intro}
\suppressfloats[t]

\begin{figure}[t]
\centering
\includegraphics[width=\linewidth]{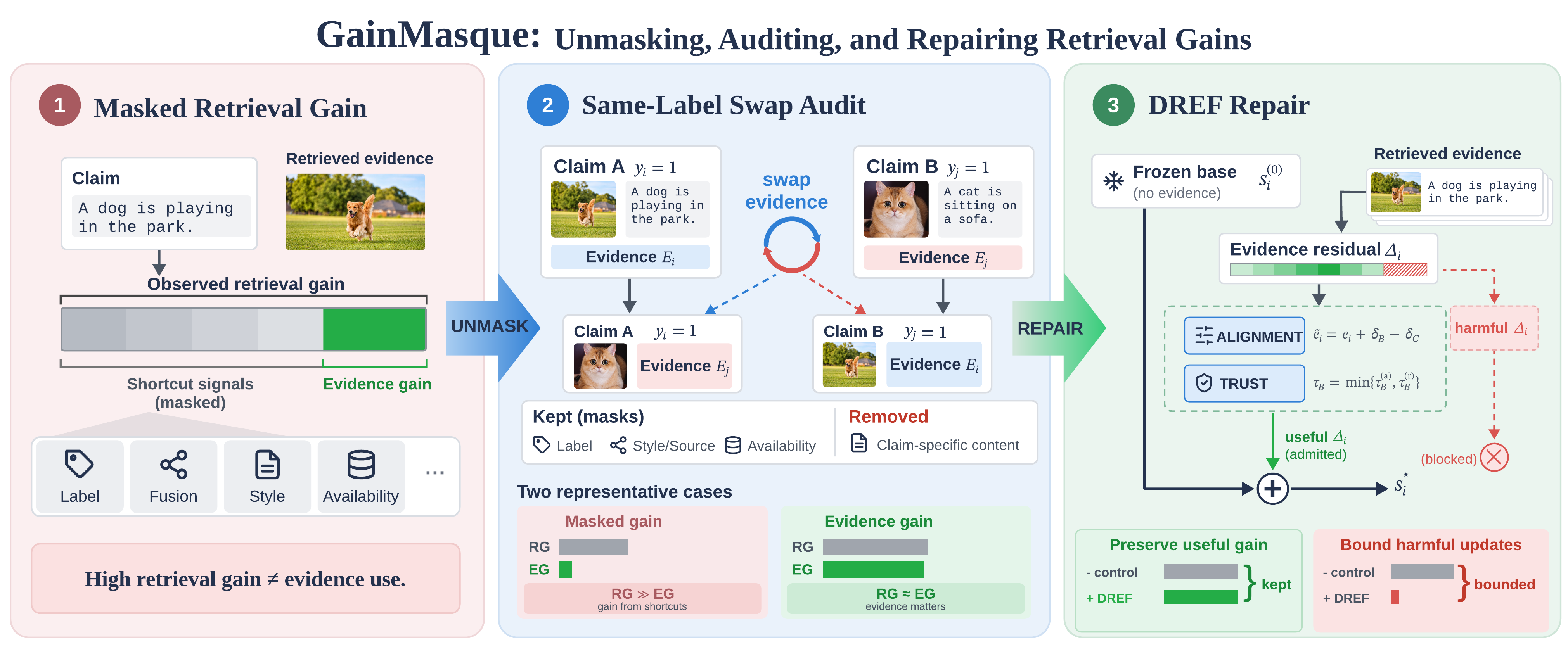}
\caption{\gm framework.
\textbf{(1)} \RG may arise from shortcuts rather than claim-specific evidence.
\textbf{(2)} Same-label swaps preserve label-level cues while breaking claim--evidence alignment; \EG measures the claim-specific component of \RG.
\textbf{(3)} \dref aligns evidence residuals to the frozen base and applies dual trust, preserving useful gains while limiting harmful updates.}
\label{fig:gainmasque}
\end{figure}

Incorrect information is increasingly presented in multimodal forms that combine text, images, and other media, motivating automatic methods for content verification and detection
\citep{shu2017fake,zhou2020survey,abdali2024multi,zhong2024multimodal,huang2025sida}.
Recent systems increasingly augment content representations with external knowledge or retrieved evidence
\citep{lewis2020retrieval,zhang2019multi,abdelnabi2022open}. However, retrieval gain alone does not show that the model actually uses claim-specific evidence. A detector may instead improve because retrieval introduces label-correlated, source-specific, availability, or fusion effects that remain predictive even when the retrieved content is not relevant to the claim.

Prior evaluations do not clearly separate these possibilities. Knowledge-augmented detectors typically measure the accuracy gained after external evidence is added, while robustness studies replace retrieved evidence with irrelevant or random context \citep{shi2023large,yoran2024making}.
Such interventions remove both claim-specific information and label-level signals, making it difficult to determine which part of the gain actually depends on claim--evidence alignment. To distinguish this distinction, the comparison must preserve label-level properties while breaking the alignment between a claim and its evidence.

We introduce \gm, a framework for auditing and repairing retrieval-augmented multimodal incorrect information detection. \gm distinguishes \emph{retrieval gain} (RG), the improvement obtained after adding a claim's evidence, from \emph{evidence gain} (EG), the portion of that improvement removed when the evidence is replaced by same-label evidence from another claim. Their difference is the \emph{masked retrieval gain}: the gain that remains after claim--evidence alignment is broken. The resulting same-label swap preserves label, source, and evidence availability while removing claim-specific evidence content, allowing retrieval gain to be decomposed into evidence-dependent and masked components.

Across Twitter \citep{boididou2015verifying}, Weibo \citep{jin2017multimodal}, NewsCLIPpings \citep{luo2021newsclippings}, VERITE \citep{papadopoulos2024verite}, MOCHEG \citep{yao2023end}, and AVeriTeC \citep{schlichtkrull2023averitec}, the audit reveals four recurring sources of masked retrieval gain: \textbf{label transfer}, \textbf{fusion shift}, \textbf{source style}, and \textbf{evidence availability}.
These findings show that retrieval gain can remain even when claim-specific evidence is removed.
We therefore introduce Decoupled Residual Evidence Fusion (\dref), which keeps the base predictor frozen, aligns the evidence residual relative to the base prediction, and controls its contribution through relevance- and agreement-based trust.
Rather than treating evidence as an independent predictor, \dref regulates when and how evidence may modify a frozen decision, preserving useful evidence gains while limiting harmful updates under unreliable retrieval.

Our contributions are threefold:
\begin{itemize}
    \item We introduce \gm, which separates retrieval gain from claim-specific evidence gain through a same-label evidence swap that preserves label-level signals while breaking claim--evidence alignment.

    \item We identify four recurring sources of masked retrieval gain---label transfer, fusion shift, source style, and evidence availability---showing that retrieval improvements can persist without claim-specific evidence use.

    \item We introduce \dref, a decision-level repair that combines base-referenced alignment with relevance- and agreement-based trust to preserve useful evidence contributions while limiting harmful prediction shifts, without retraining the base predictor.
\end{itemize}

Across six datasets, multiple retrieval and fusion designs, diverse vision-language backbones, and external retrieval and reading systems, retrieval gain frequently exceeds evidence gain, while \dref substantially reduces the harm caused by corrupted and adversarial evidence.

\section{Related work}\label{sec:related}

\subsection{Evaluating whether the evidence is used}
\label{sec:related-controls}

Evidence use is commonly tested by removing or perturbing inputs.
Partial-input baselines show that evidence alone can rival claim--evidence input in fact-checking
\citep{hansen2021automatic}, while such failures do not by themselves validate a dataset
\citep{feng2019misleading}.
Multimodal controls permute or remove cross-modal information
\citep{gat2021perceptual,hessel2020does}; retrieval-augmented models replace passages with
irrelevant or random ones \citep{shi2023large,yoran2024making,cuconasu2024power}; and dataset
audits remove leaked evidence \citep{glockner2022missing}.
Similarity-based incorrect-information detectors can likewise perform strongly through shortcuts
rather than factuality \citep{papadopoulos2025similarity}. These controls typically remove both claim-specific content and label-correlated signals, making
their effects difficult to separate.
Our same-label swap instead preserves label, source, and evidence availability while breaking
claim--evidence alignment.
It is related to within-class permutation \citep{ojala2010permutation} and constrained multimodal
redundancy analysis \citep{liang2023quantifying}, but uses this intervention to test whether retrieval
gain depends on claim-specific evidence.
To our knowledge, such a label-preserving swap has not been used to audit retrieval gain in
fact-checking or retrieval-augmented evaluation.

\subsection{Calibrating and trusting an auxiliary signal}
\label{sec:related-calibration}

Prior work improves auxiliary predictions through score combination and calibration
\citep{wolpert1992stacked,platt1999probabilistic,steyerberg2004validation,zhou2024batch},
held-out safety constraints \citep{thomas2019preventing}, relevance-aware retrieval control
\citep{yan2024corrective}, and agreement-based reliability estimation
\citep{baek2022agreement}.
\dref instead treats evidence as a residual update to a frozen predictor, aligning it relative to the
base prediction and controlling its influence through complementary relevance and agreement trust. More broadly, multimodal detectors often fuse textual, visual, and knowledge features into a single
representation, obscuring how auxiliary evidence changes predictions and exposing fusion to
heterogeneous or unreliable signals.
More importantly, retrieval gains are rarely tested against evidence that is wrong for the claim.
\gm addresses this gap with an explicit evidence-use audit, using a modular detector and fusion
mechanism to expose when noisy evidence produces masked rather than claim-specific gain.

\section{Methodology}\label{sec:method}

We introduce the components of \gm, as illustrated in Figure~\ref{fig:gainmasque}. Our objective is to measure how much of a retrieval gain is evidence gain, and then to repair how evidence shapes a frozen prediction. We first define retrieval gain, evidence gain, and masked gain together with the audit used to estimate them, and then introduce \dref, our decision-level repair.

\subsection{Problem definition: retrieval and evidence gain}
\label{sec:method-problem}

Retrieval-augmented prediction is typically evaluated by comparing a model with and without retrieved evidence. Given an information unit $x_i$ with label $y_i$, let $E_i$ denote its evidence and $f(x_i,E_i)$ the model output when evidence $E_i$ is provided. We consider three evidence conditions: the unit's related evidence $E_i$, no evidence $\varnothing$, and swapped evidence $E_{\pi(i)}$ from another unit with the same label. Let $\mathcal{A}_{E_i}$, $\mathcal{A}_{\varnothing}$, and $\mathcal{A}_{E_j}$ denote the corresponding accuracies. We define
\begin{equation}
\RG=\mathcal A_{E_i}-\mathcal A_{\varnothing},
\qquad
\EG=\mathcal A_{E_i}-\mathcal A_{E_j}.
\end{equation}

\RG measures the change in prediction accuracy after evidence is introduced. For the swap, $E_{\pi(i)}$ comes from another unit with the same label while matching the evidence source and availability. \EG measures the accuracy change induced by breaking this claim--evidence alignment. Together, $\RG-\EG$ is the residual gain after the swap, which we refer to as a \emph{masked retrieval gain}: an observed retrieval improvement that masks the absence of evidence use. Our objective is therefore not only to measure whether retrieval improves prediction, but to determine how much of that improvement actually depends on claim-specific evidence, identify why the remaining gain survives, and control how the evidence signal modifies a frozen prediction.

\subsection{The \gm audit}
\label{sec:method-audit}

\paragraph{Same-label evidence swap.}
Let $\mathcal{D}=\{(x_i,y_i,E_i,S_i)\}_{i=1}^{N}$ denote an evaluation set, where $S_i$ denotes the evidence source and
$h_i=\mathbb{I}[E_i\neq\varnothing]$ indicates evidence availability. The candidate swap partners for $x_i$ are
\begin{equation}
\Omega_i
=
\left\{
j\in[N]\setminus\{i\}
:
y_j=y_i,\;
S_j=S_i,\;
h_j=h_i
\right\}.
\end{equation}
We select $\pi(i)\in\Omega_i$ and define the swapped evidence as $E_{\pi(i)}$. For each $x_i$, the audit evaluates the same fixed system under $E_i$, $E_{\pi(i)}$, and $\varnothing$, corresponding to matched evidence, same-label swapped evidence, and no evidence, respectively. The intervention changes only the evidence while keeping the claim and prediction system fixed.

\paragraph{Row-level interleaving.}
For batch-adaptive methods, we interleave matched and swapped evidence over approximately half of each evaluation batch, so that the intervention itself does not become an unrestricted batch-level shift cue.

\paragraph{Diagnostic controls.}
When a gain remains after the same-label swap, we use targeted interventions to test for event overlap, fusion effects, source style, evidence availability, and batch-level adaptation. These controls identify four recurring sources of masked retrieval gain: label transfer, fusion shift, style, and availability, and the intervention for each control is provided in Section~\ref{sec:exp}.

\subsection{\dref: Repairing Evidence}
\label{sec:method-dref}

The \gm audit determines how much of a retrieval gain depends on claim-specific evidence. Then, \dref controls how the evidence signal is allowed to modify a frozen prediction. Let $s_i^{(0)}$ denote the log-odds produced by the frozen base predictor for $x_i$, and let $e_i$ denote the evidence score produced by a trained evidence scorer. We write the evidence-aligned residual as
\begin{equation}
\Delta_i = \beta \tilde e_i + b,
\end{equation}
where $\tilde e_i$ is the aligned evidence score and $(\beta,b)$ are fitted on labeled calibration data.

Let $\mathcal{S}^{+}$ represent the set of evidence sources admitted on held-out calibration data. The effective contribution of evidence on instance $x_i$ in test batch $B$ is
\begin{equation}
\omega_{i,B}
=
\mathbb{I}\!\left[S_i\in\mathcal{S}^{+}\right]
\mathbb{I}\!\left[E_i\neq\varnothing\right]
\tau_B,
\qquad
\omega_{i,B}\in[0,1],
\end{equation}
where $\tau_B$ is a label-free trust coefficient defined below. The repaired prediction is then
\begin{equation}
s_i^{\star}
=
s_i^{(0)}
+
\omega_{i,B}\Delta_i
\label{eq:dref}
\end{equation}
and therefore evidence acts only as a controlled residual update to the frozen base prediction.

\paragraph{Base-referenced alignment.}
In our \dref framework, the evidence score is used as a residual rather than as an independent prediction; its test-time behavior is aligned relative to the frozen base. Let
\begin{equation}
\hat y_i^{(0)}
=
\mathbb{I}\!\left[s_i^{(0)}>0\right]
\end{equation}
denote the base prediction, and let
$\mathcal{B}_E=\{i\in B:E_i\neq\varnothing\}$ denote the evidence-bearing instances in test batch $B$. We estimate the test-time offset
\begin{equation}
\delta_B
=
\arg\min_{\delta}
\sum_{i\in\mathcal{B}_E}
\operatorname{BCE}
\left(
\sigma(e_i+\delta),
\hat y_i^{(0)}
\right),
\end{equation}
and align the evidence score by
\begin{equation}
\tilde e_i
=
e_i
+
\left(
\delta_B-\delta_{\mathcal C}
\right),
\label{eq:dref-align}
\end{equation}
where $\delta_{\mathcal C}$ is the calibration term estimated on the labeled calibration split $\mathcal C$. Thus, the calibration split provides the anchor, while the frozen base provides a label-free test-time reference. At test time, only the alignment offset $\delta_B$ is re-estimated; $\beta$ and $b$ remain fixed.

\paragraph{Dual trust control.}
Alignment determines the evidence residual proposed by evidence; dual trust determines how strongly that residual may modify the frozen prediction. We use two complementary signals: agreement with the frozen base and claim--evidence relevance. Let $\mathcal{G}(B)$ measure agreement between the aligned evidence scores and base predictions on test-time batch $B$, and let $\mathcal{R}(B)$ denote the mean claim--evidence relevance score. We define
\begin{equation}
\tau_B^{(a)}
=
\Pi_{[0,1]}
\left(
\frac{\mathcal{G}(B)}
     {\mathcal{G}(\mathcal{C})}
\right),
\label{eq:agreement-trust}
\end{equation}
and
\begin{equation}
\tau_B^{(r)}
=
\Pi_{[0,1]}
\left(
\frac{\mathcal{R}(B)-\mathcal{R}^{-}}
     {\mathcal{R}^{+}-\mathcal{R}^{-}}
\right)
\kappa(B),
\label{eq:relevance-trust}
\end{equation}
where $\mathcal{C}$ is the calibration split, $\mathcal{R}^{+}$ and $\mathcal{R}^{-}$ are matched- and mismatched-evidence relevance references, respectively, and $\kappa(B)\in[0,1]$ measures consistency with the calibration distribution. The final trust coefficient is the conservative conjunction
\begin{equation}
\tau_B
=
\min\left\{
\tau_B^{(a)},
\tau_B^{(r)}
\right\}.
\label{eq:dref-trust}
\end{equation}

The two factors address complementary failure modes: relevance suppresses evidence that is poorly matched to the claim, whereas agreement suppresses evidence whose proposed update conflicts with the frozen base prediction.

\section{Experiments}\label{sec:exp}
In this section, we conduct experiments on multiple multimodal benchmark datasets to evaluate our \gm audit and \dref repair framework. We first introduce the experimental setup, including the datasets, evaluated models, evidence sources, and experimental settings. We then report the audit results and analyze the sources of masked retrieval gain. Furthermore, we evaluate \dref under different backbones, corrupted evidence, search agents, and external evidence readers to study its robustness and generalization.

\subsection{Experimental setup}\label{sec:exp-setup}

\paragraph{Scope.}
The \gm audit covers six datasets---Twitter \citep{boididou2015verifying},
Weibo \citep{jin2017multimodal}, NewsCLIPpings \citep{luo2021newsclippings},
VERITE \citep{papadopoulos2024verite}, MOCHEG \citep{yao2023end}, and
AVeriTeC \citep{schlichtkrull2023averitec}---with \dref evaluated on MOCHEG
and AVeriTeC and its admission mechanism additionally tested on NewsCLIPpings,
VERITE, and Twitter.
The main backbone is Qwen3-VL-8B; additional experiments cover multiple
integration designs and retrieval/search agents, twelve VLMs (2B--72B), and
open and closed readers across training-bank, gold, retrieved-passage, and
live-web evidence.

\paragraph{Protocol.}
Unless otherwise specified, results are mean $\pm$ standard deviation over three
seeds; the MOCHEG backbone study reports the median across twelve models.
Each \EG uses one same-label swap draw, and robustness spans eight corruption
families at multiple rates.

\subsection{Retrieval Gain Decomposition}\label{sec:exp-masked}
\begin{table*}[t]
\caption{\textbf{Masked retrieval gains.}
\MG measures the gain that remains after claim–evidence alignment is broken: \MG$=\RG-\EG$.}
\label{tab:masked}
\centering
\small
\setlength{\tabcolsep}{3.2pt}
\renewcommand{\arraystretch}{1.15}
\sisetup{
  mode = text,
  detect-family = true,
  detect-weight = true,
  table-format = +2.2,
  retain-explicit-plus,
  input-signs = +-,
}
\begin{tabularx}{\textwidth}{
  @{}
  >{\RaggedRight\arraybackslash\hsize=1.25\hsize}X
  >{\RaggedRight\arraybackslash\hsize=0.85\hsize}X
  >{\hspace{15pt}\color{rgText}}S[table-format=+2.2]
  >{\color{egBlue}}S[table-format=+2.2]
  >{\color{mgText}}S[table-format=+2.2]
  @{\hspace{-5pt}}
  >{\RaggedRight\arraybackslash\hsize=1.05\hsize}X
  @{}
}
\toprule
\textbf{Design}
&
\textbf{Dataset}
&
{\textbf{RG\,$\uparrow$}}
&
{\textbf{EG\,$\uparrow$}}
&
{\textbf{MG}}
&
\textbf{Diagnosis}
\\
\midrule
\grouphead{maskOrange}
{Full gain masked}
{Swapping removes little of the reported gain.}

\rowcolor{maskTint}
Training bank, seen
&
Twitter
&
+3.9
&
-0.5
&
\bfseries +4.4
&
\masktag{label transfer}
\\

\rowcolor{maskTint}
Training bank
&
Weibo
&
+1.1
&
-2.8
&
\bfseries +3.9
&
\masktag{label transfer}
\\

\rowcolor{maskTint}
Gated fusion
&
NewsCLIPpings
&
+2.0
&
+0.2
&
\bfseries +1.8
&
\masktag{fusion shift}
\\

\grouphead{subtle}
{No gain to decompose}
{Retrieval does not improve over the no-retrieval baseline.}
\rowcolor{noteTint}
Training bank, unseen
&
Twitter
&
-0.8
&
-0.1
&
-0.7
&
\masktag{no gain}
\\
\grouphead{maskOrange}
{Most gain masked}
{Only a small evidence-specific component remains.}

\rowcolor{partialTint}
Evidence scorer
&
MOCHEG
&
+7.3
&
+1.7
&
\bfseries +5.6
&
\masktag{source style}
\\
\grouphead{subtle}
{Availability}
{Evidence availability changes performance.}

\rowcolor{noteTint}
Evidence fusion
&
MOCHEG
&
-8.4
&
\multicolumn{1}{c}{---}
&
\multicolumn{1}{c}{---}
&
\masktag{Availability}
\\
\grouphead{genTeal}
{Gain is evidence-dependent}
{Swapping removes the gain or makes the evidence noisy.}

\rowcolor{genTint}
Live reverse-image
&
NewsCLIPpings
&
+3.4
&
+3.4
&
\bfseries 0.0
&
\gentag{evidence-dependent}
\\

\rowcolor{genTint}
Reader-conditioned
&
AVeriTeC
&
+11.2
&
+14.4
&
\bfseries -3.2
&
\gentag{evidence-dependent}
\\
\bottomrule
\end{tabularx}
\end{table*}

We first examine whether retrieval gain depends on claim-specific evidence. Table~\ref{tab:masked} shows that most positive training-bank gains and the gated-fusion gain survive same-label swapping; across the six datasets, \EG\ is non-positive in 31 of 36 training-bank measurements. The MOCHEG evidence scorer retains a substantial masked component, whereas the live reverse-image and reader-conditioned settings lose the gain under swapping. Availability is the exception because the swap preserves evidence presence, so its effect is exposed by a separate control. Section~\ref{sec:exp-audit} analyzes the mechanisms behind these masked gains.

\begin{figure*}[t]
\centering
\begin{subfigure}[t]{0.48\textwidth}
  \centering
  \includegraphics[width=\linewidth]{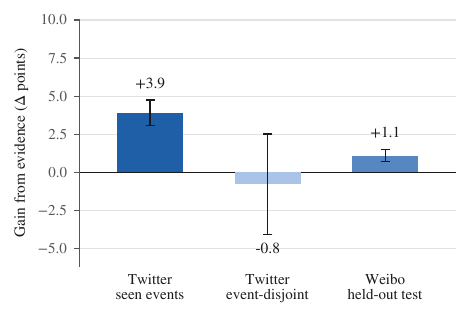}
  \caption{\textbf{Label transfer}}
\end{subfigure}
\hfill
\begin{subfigure}[t]{0.48\textwidth}
  \centering
  \includegraphics[width=\linewidth]{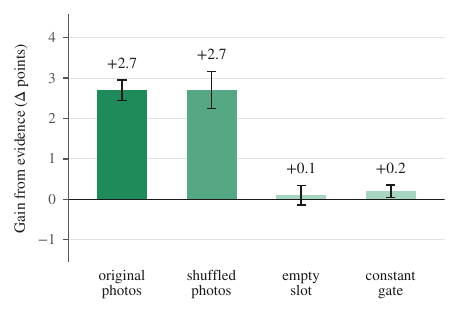}
  \caption{\textbf{Fusion shift}}
\end{subfigure}

\vspace{0.7em}

\begin{subfigure}[t]{0.48\textwidth}
  \centering
  \includegraphics[width=\linewidth]{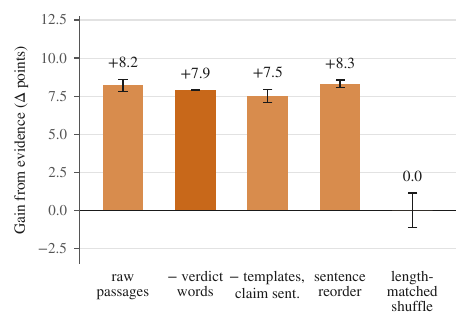}
  \caption{\textbf{Style}}
\end{subfigure}
\hfill
\begin{subfigure}[t]{0.48\textwidth}
  \centering
  \includegraphics[width=\linewidth]{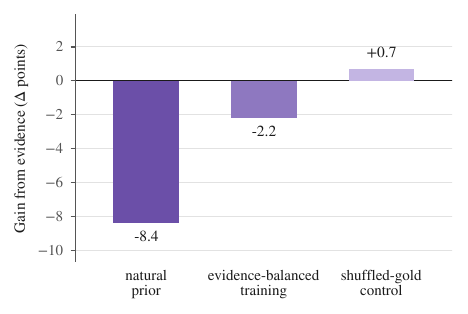}
  \caption{\textbf{Availability}}
\end{subfigure}
\caption{Four sources of masked retrieval gain. Bars are gains from evidence in accuracy points under each diagnostic; error bars show sample standard deviations where available.}
\label{fig:sources}
\end{figure*}

\subsection{Sources of Masked Retrieval Gain}\label{sec:exp-audit}

We next ask why retrieval gain can remain after claim--evidence alignment is broken.
Figure~\ref{fig:sources} summarizes four recurring mechanisms identified by the \gm audit.

\paragraph{Masked-gain sources.}
On Twitter, the training-bank gain appears for seen events but disappears on the event-disjoint split;
within the bank, 86\% of examples share an image with a nearest neighbor with 100\% label agreement,
supporting label transfer rather than claim-specific evidence use.
On NewsCLIPpings, shuffling retrieved images preserves the gain, while empty-input and constant-gate
controls nearly remove it, indicating an input-dependent fusion shift.
On MOCHEG, the gain survives targeted content removal and sentence reordering but vanishes under
length-matched shuffling, implicating label-correlated source style.
Separately, balancing evidence availability largely removes the availability effect, showing that evidence
presence itself can act as a shortcut that survives the swap.

\paragraph{Evidence-dependent gains.}
By contrast, the live reverse-image source on NewsCLIPpings and the reader-conditioned scorer on
AVeriTeC lose the retrieval gain under same-label swapping.
Removing the claim from the AVeriTeC reader further lowers AUROC from 0.964--0.970 to 0.78--0.81.
Together, these results support joint claim--evidence conditioning as an important ingredient of
evidence-dependent gain.

\begin{table*}[t]
\caption{\textbf{\dref repair component trade-offs.}
\RG is the three-seed mean clean gain over the no-evidence base using gold evidence.
$\Delta_{\min}$ is the minimum, over corruption families, of the three-seed mean per-seed worst accuracy change across $r\in\{0.25,0.5,0.75,1.0\}$, using corrupted variants of the same evidence (higher is better).}
\label{tab:dref-components}

\centering
\small
\setlength{\tabcolsep}{4.2pt}
\renewcommand{\arraystretch}{1.06}

\begin{tabularx}{\textwidth}{
  @{}
  >{\RaggedRight\arraybackslash\hsize=1.85\hsize}X
  >{\centering\arraybackslash\hsize=0.79\hsize}X
  >{\centering\arraybackslash\hsize=0.79\hsize}X
  >{\centering\arraybackslash\hsize=0.79\hsize}X
  >{\centering\arraybackslash\hsize=0.79\hsize}X
  @{}
}

\toprule

\multirow{2}{*}{\textbf{Configuration}}
&
\multicolumn{2}{c}{
  \textcolor{headNavy}{\textbf{MOCHEG}}
}
&
\multicolumn{2}{c}{
  \textcolor{sectionGreen}{\textbf{AVeriTeC}}
}
\\

\cmidrule(lr){2-3}
\cmidrule(lr){4-5}

&
\textcolor{ownBlue}{\textbf{RG $\uparrow$}}
&
\textcolor{swapRed}{\textbf{$\Delta_{\min}\uparrow$}}
&
\textcolor{ownBlue}{\textbf{RG $\uparrow$}}
&
\textcolor{swapRed}{\textbf{$\Delta_{\min}\uparrow$}}
\\

\midrule

\rowcolor{softBlue}
\multicolumn{5}{@{}l@{}}{
  \textcolor{sectionBlue}{\large$\blacksquare$}\hspace{0.5em}
  \textbf{DREF repair variants}
}
\\

Residual
&
\textcolor{ownBlue}{-8.6}
&
\textcolor{swapRed}{-56.1}
&
\textcolor{ownBlue}{+12.8}
&
\textcolor{swapRed}{-2.7}
\\

Base-referenced alignment
&
\textcolor{ownBlue}{+7.9}
&
\textcolor{swapRed}{-66.6}
&
\textcolor{ownBlue}{+11.7}
&
\textcolor{swapRed}{-2.1}
\\

Alignment + relevance trust
&
\textcolor{ownBlue}{+7.9}
&
\textcolor{swapRed}{-12.5}
&
\textcolor{ownBlue}{+10.7}
&
\textcolor{swapRed}{-0.6}
\\

Alignment + agreement trust
&
\textcolor{ownBlue}{+7.4}
&
\textcolor{swapRed}{-1.6}
&
\textcolor{ownBlue}{+10.5}
&
\textcolor{swapRed}{-2.1}
\\

\textbf{\dref\ (dual trust)}
&
\textbf{\textcolor{ownBlue}{+7.4}}
&
\textbf{\textcolor{swapRed}{-0.6}}
&
\textbf{\textcolor{ownBlue}{+10.4}}
&
\textbf{\textcolor{swapRed}{-0.6}}
\\

\bottomrule

\end{tabularx}

\vspace{3pt}

\end{table*}

\begin{table*}[t]
\caption{\textbf{\dref across 12 frozen backbones on MOCHEG.}
Gold-evidence results are three-seed means; retrieval uses relevance-weighted lexical top-3 passages with dual trust. Rows are ordered by size.
$\Delta$, $\Delta_{\min}$, and $\Delta_{\mathrm{ret}}$ are point changes from base accuracy $A_0$; $\Delta_{\min}$ is the worst loss across eight corruption families and rates 0.25--1.0.
AUROC/NLL show base/\dref values, and $\tau_B$ is agreement trust on clean gold evidence. Trust and alignment are re-estimated per evaluated batch.}
\label{tab:dref-backbones}
\centering
\small
\setlength{\tabcolsep}{3.2pt}
\renewcommand{\arraystretch}{1.04}

\begin{tabularx}{\textwidth}{
  @{}
  >{\RaggedRight\arraybackslash\hsize=1.95\hsize}X
  >{\centering\arraybackslash\hsize=0.60\hsize}X
  >{\centering\arraybackslash\hsize=0.60\hsize}X
  >{\centering\arraybackslash\hsize=0.62\hsize}X
  >{\centering\arraybackslash\hsize=0.62\hsize}X
  >{\centering\arraybackslash\hsize=0.62\hsize}X
  >{\centering\arraybackslash\hsize=0.84\hsize}X
  >{\centering\arraybackslash\hsize=0.84\hsize}X
  >{\centering\arraybackslash\hsize=0.50\hsize}X
  >{\centering\arraybackslash\hsize=0.52\hsize}X
  >{\centering\arraybackslash\hsize=0.52\hsize}X
  >{\centering\arraybackslash\hsize=0.52\hsize}X
  @{}
}

\toprule

\multirow{2}{*}{\textbf{Backbone}}
&
\multicolumn{2}{c}{
  \textcolor{headNavy}{\textbf{Base}}
}
&
\multicolumn{2}{c}{
  \textcolor{revPurple}{\textbf{Alignment}}
}
&
\multicolumn{5}{c}{
  \textcolor{sectionGreen}{\textbf{\dref}}
}
&
\multicolumn{1}{c}{
  \textcolor{ownBlue}{\textbf{Ret.}}
}
&
\multicolumn{1}{c}{
  \textcolor{swapRed}{\textbf{Audit}}
}
\\

\cmidrule(lr){2-3}
\cmidrule(lr){4-5}
\cmidrule(lr){6-10}
\cmidrule(lr){11-11}
\cmidrule(l){12-12}

&
\textcolor{headNavy}{$A_0$}
&
\textcolor{headNavy}{$P_{\mathrm{conf}}$}
&
\textcolor{revPurple}{$\Delta$}
&
\textcolor{swapRed}{$\Delta_{\min}$}
&
\textcolor{sectionGreen}{$\Delta$}
&
\textcolor{sectionGreen}{{AUROC}}
&
\textcolor{sectionGreen}{{NLL}}
&
\textcolor{swapRed}{$\Delta_{\min}$} 
&
\textcolor{sectionGreen}{$\tau_B$}
&
\textcolor{ownBlue}{$\Delta_{\mathrm{ret}}$}
&
\textcolor{swapRed}{{EG}}
\\

\midrule

Qwen3-VL-2B
&
0.615
&
0.671
&
\textcolor{revPurple}{+14.1}
&
\textcolor{swapRed}{-61.2}
&
\textcolor{drefGray}{+0.0}
&
\makecell[c]{
  0.679\\[-2pt]
  {\scriptsize\textcolor{sectionGreen}{$\to 0.679$}}
}
&
\makecell[c]{
  0.678\\[-2pt]
  {\scriptsize\textcolor{sectionGreen}{$\to 0.678$}}
}
&
\textcolor{swapRed}{-0.2}
&
\textcolor{sectionGreen}{0.00}
&
\textcolor{ownBlue}{+5.0}
&
\textcolor{swapRed}{-4.3}
\\

Qwen3.5-2B
&
0.632
&
0.710
&
\textcolor{revPurple}{+11.2}
&
\textcolor{swapRed}{-58.0}
&
\textcolor{drefGreen}{\textbf{+11.1}}
&
\makecell[c]{
  0.721\\[-2pt]
  {\scriptsize\textcolor{sectionGreen}{$\to 0.835$}}
}
&
\makecell[c]{
  0.655\\[-2pt]
  {\scriptsize\textcolor{sectionGreen}{$\to 0.521$}}
}
&
\textcolor{swapRed}{-0.8}
&
\textcolor{sectionGreen}{0.79}
&
\textcolor{ownBlue}{+5.5}
&
\textcolor{swapRed}{+3.3}
\\

Qwen3.5-4B
&
0.658
&
0.745
&
\textcolor{revPurple}{+9.1}
&
\textcolor{swapRed}{-58.5}
&
\textcolor{drefGreen}{\textbf{+6.8}}
&
\makecell[c]{
  0.744\\[-2pt]
  {\scriptsize\textcolor{sectionGreen}{$\to 0.835$}}
}
&
\makecell[c]{
  0.622\\[-2pt]
  {\scriptsize\textcolor{sectionGreen}{$\to 0.525$}}
}
&
\textcolor{swapRed}{-0.5}
&
\textcolor{sectionGreen}{0.60}
&
\textcolor{ownBlue}{+4.0}
&
\textcolor{swapRed}{+0.1}
\\

Qwen3-VL-4B
&
0.688
&
0.779
&
\textcolor{revPurple}{+8.0}
&
\textcolor{swapRed}{-63.5}
&
\textcolor{drefGreen}{\textbf{+7.8}}
&
\makecell[c]{
  0.763\\[-2pt]
  {\scriptsize\textcolor{sectionGreen}{$\to 0.867$}}
}
&
\makecell[c]{
  0.591\\[-2pt]
  {\scriptsize\textcolor{sectionGreen}{$\to 0.474$}}
}
&
\textcolor{swapRed}{-0.2}
&
\textcolor{sectionGreen}{0.82}
&
\textcolor{ownBlue}{+3.7}
&
\textcolor{swapRed}{+0.6}
\\

Qwen2.5-VL-7B
&
0.724
&
0.813
&
\textcolor{revPurple}{+6.3}
&
\textcolor{swapRed}{-58.5}
&
\textcolor{drefGreen}{\textbf{+5.6}}
&
\makecell[c]{
  0.789\\[-2pt]
  {\scriptsize\textcolor{sectionGreen}{$\to 0.874$}}
}
&
\makecell[c]{
  0.559\\[-2pt]
  {\scriptsize\textcolor{sectionGreen}{$\to 0.457$}}
}
&
\textcolor{swapRed}{-1.2}
&
\textcolor{sectionGreen}{0.87}
&
\textcolor{ownBlue}{+2.2}
&
\textcolor{swapRed}{-0.1}
\\

InternVL3.5-8B
&
0.705
&
0.792
&
\textcolor{revPurple}{+6.6}
&
\textcolor{swapRed}{-62.0}
&
\textcolor{drefGreen}{\textbf{+7.1}}
&
\makecell[c]{
  0.782\\[-2pt]
  {\scriptsize\textcolor{sectionGreen}{$\to 0.858$}}
}
&
\makecell[c]{
  0.582\\[-2pt]
  {\scriptsize\textcolor{sectionGreen}{$\to 0.484$}}
}
&
\textcolor{swapRed}{-0.1}
&
\textcolor{sectionGreen}{0.63}
&
\textcolor{ownBlue}{+3.5}
&
\textcolor{swapRed}{+3.7}
\\

Qwen3-VL-8B
&
0.708
&
0.790
&
\textcolor{revPurple}{+7.9}
&
\textcolor{swapRed}{-66.6}
&
\textcolor{drefGreen}{\textbf{+7.4}}
&
\makecell[c]{
  0.793\\[-2pt]
  {\scriptsize\textcolor{sectionGreen}{$\to 0.878$}}
}
&
\makecell[c]{
  0.590\\[-2pt]
  {\scriptsize\textcolor{sectionGreen}{$\to 0.451$}}
}
&
\textcolor{swapRed}{-0.6}
&
\textcolor{sectionGreen}{0.76}
&
\textcolor{ownBlue}{+3.7}
&
\textcolor{swapRed}{+1.2}
\\

Qwen3.5-9B
&
0.700
&
0.796
&
\textcolor{revPurple}{+7.0}
&
\textcolor{swapRed}{-56.7}
&
\textcolor{drefGreen}{\textbf{+5.1}}
&
\makecell[c]{
  0.805\\[-2pt]
  {\scriptsize\textcolor{sectionGreen}{$\to 0.870$}}
}
&
\makecell[c]{
  0.591\\[-2pt]
  {\scriptsize\textcolor{sectionGreen}{$\to 0.495$}}
}
&
\textcolor{swapRed}{-1.1}
&
\textcolor{sectionGreen}{0.55}
&
\textcolor{ownBlue}{+4.0}
&
\textcolor{swapRed}{+0.6}
\\

Gemma-4-12B
&
0.723
&
0.821
&
\textcolor{revPurple}{+7.6}
&
\textcolor{swapRed}{-65.4}
&
\textcolor{drefGreen}{\textbf{+7.6}}
&
\makecell[c]{
  0.821\\[-2pt]
  {\scriptsize\textcolor{sectionGreen}{$\to 0.892$}}
}
&
\makecell[c]{
  0.549\\[-2pt]
  {\scriptsize\textcolor{sectionGreen}{$\to 0.421$}}
}
&
\textcolor{swapRed}{-0.4}
&
\textcolor{sectionGreen}{0.79}
&
\textcolor{ownBlue}{+1.9}
&
\textcolor{swapRed}{-0.1}
\\

Qwen3-VL-32B
&
0.738
&
0.838
&
\textcolor{revPurple}{+6.7}
&
\textcolor{swapRed}{-63.8}
&
\textcolor{drefGreen}{\textbf{+6.6}}
&
\makecell[c]{
  0.822\\[-2pt]
  {\scriptsize\textcolor{sectionGreen}{$\to 0.898$}}
}
&
\makecell[c]{
  0.544\\[-2pt]
  {\scriptsize\textcolor{sectionGreen}{$\to 0.417$}}
}
&
\textcolor{swapRed}{-0.7}
&
\textcolor{sectionGreen}{0.73}
&
\textcolor{ownBlue}{+2.2}
&
\textcolor{swapRed}{+1.9}
\\

InternVL3-38B
&
0.748
&
0.852
&
\textcolor{revPurple}{+6.2}
&
\textcolor{swapRed}{-59.2}
&
\textcolor{drefGreen}{\textbf{+6.0}}
&
\makecell[c]{
  0.834\\[-2pt]
  {\scriptsize\textcolor{sectionGreen}{$\to 0.895$}}
}
&
\makecell[c]{
  0.528\\[-2pt]
  {\scriptsize\textcolor{sectionGreen}{$\to 0.418$}}
}
&
\textcolor{swapRed}{-0.7}
&
\textcolor{sectionGreen}{0.80}
&
\textcolor{ownBlue}{+3.5}
&
\textcolor{swapRed}{+0.3}
\\

Qwen2.5-VL-72B
&
0.778
&
0.902
&
\textcolor{revPurple}{+4.2}
&
\textcolor{swapRed}{-56.1}
&
\textcolor{drefGreen}{\textbf{+4.1}}
&
\makecell[c]{
  0.877\\[-2pt]
  {\scriptsize\textcolor{sectionGreen}{$\to 0.908$}}
}
&
\makecell[c]{
  0.468\\[-2pt]
  {\scriptsize\textcolor{sectionGreen}{$\to 0.404$}}
}
&
\textcolor{swapRed}{-0.4}
&
\textcolor{sectionGreen}{0.73}
&
\textcolor{ownBlue}{+1.9}
&
\textcolor{swapRed}{+0.9}
\\

\bottomrule

\end{tabularx}

\end{table*}

\subsection{\dref repair framework}\label{sec:exp-repair}
Table~\ref{tab:dref-components} shows that base-referenced alignment restores a positive gain from the
failing calibration-fitted residual, but remains highly vulnerable to corrupted evidence; neither batch
calibration nor prior adaptation repairs this shift. Agreement and relevance trust are complementary across MOCHEG and AVeriTeC, and their combination limits the worst-case loss to -0.6 points on both datasets while retaining most of the aligned gain. Across twelve MOCHEG backbones, the retained gain has a median \EG\ of +0.6, compared with +1.7 before trust. On AVeriTeC, \dref preserves the evidence gain while substantially improving robustness relative to the scorer alone.

\begin{figure}[t]
\centering
\begin{subfigure}[t]{\linewidth}
\centering
\includegraphics[width=0.80\linewidth]{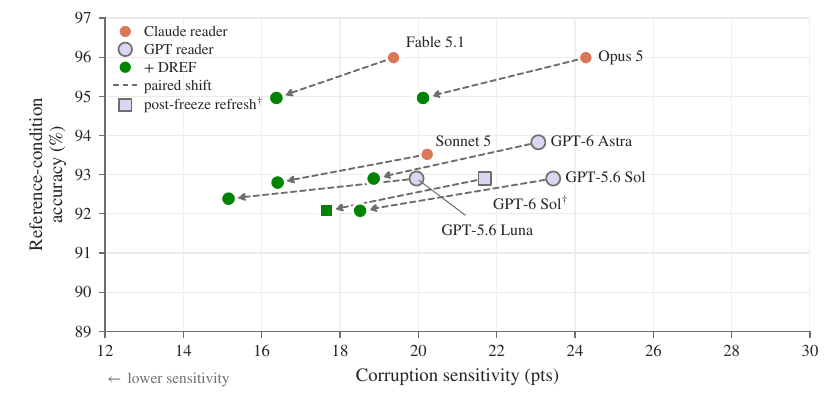}
\caption{Frontier API readers, categorical decisions, and their DREF repairs.}
\label{fig:dref_scatter_a}
\end{subfigure}\\[0.1em]
\begin{subfigure}[t]{\linewidth}
\centering
\includegraphics[width=0.80\linewidth]{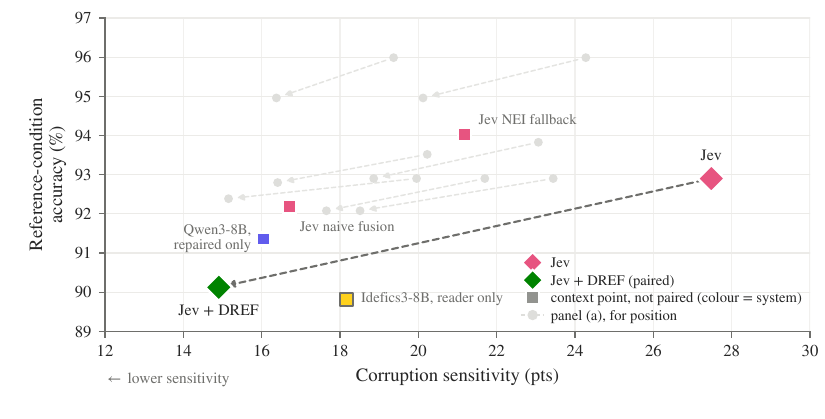}
\caption{Broader reader landscape, same axes and limits; panel (a) repeated in gray for position.}
\label{fig:dref_scatter_b}
\end{subfigure}
\caption{DREF reduces corruption sensitivity while retaining most reference-evidence accuracy (i.e., accuracy under $E_i$ (\%)) on the frozen AVeriTeC test claims. Arrows connect paired readers to their DREF repairs.}
\label{fig:dref_scatter}
\end{figure}

\begin{table*}[t]
\caption{A closed decision-native reader on AVeriTeC. Accuracy under $E_i$ is evaluated on the 324 test claims, except for the reversed-direction condition $\mathcal{R}(E_i)$, which applies to 136 claims; accuracy under $E_{\pi(i)}$ averages five partner draws per seed. $\Delta_{\min}$: the worst degradation against the claim-based reference on the matching claim set. $\mathrm{NLL}(E_i)$ is negative log-likelihood under original evidence, and $\overline{\mathrm{NLL}}$ is its mean over the three evidence conditions; both measure probabilistic predictive performance. Seed means $\pm$ sample standard deviation.}
\label{tab:jev}

\centering
\small
\setlength{\tabcolsep}{3.5pt}
\renewcommand{\arraystretch}{1.14}

\begin{tabularx}{\textwidth}{
  @{}
  >{\RaggedRight\arraybackslash\hsize=1.50\hsize}X
  >{\centering\arraybackslash\hsize=1.08\hsize}X
  >{\centering\arraybackslash\hsize=1.08\hsize}X
  >{\centering\arraybackslash\hsize=1.08\hsize}X
  >{\centering\arraybackslash\hsize=0.75\hsize}X
  >{\centering\arraybackslash\hsize=0.75\hsize}X
  >{\centering\arraybackslash\hsize=0.75\hsize}X
  @{}
}
\toprule

\multirow{2}{*}{\textbf{System}}
&
\multicolumn{3}{>{}c}{
  \textcolor{jevNavy}{\textbf{Accuracy $\uparrow$}}
}
&
\multicolumn{1}{>{}c}{
  \textcolor{jevRed}{\textbf{Robustness $\uparrow$}}
}
&
\multicolumn{2}{>{}c}{
  \textcolor{jevPurple}{\textbf{NLL $\downarrow$}}
}
\\[-0.5pt]

\cmidrule(r){2-4}
\cmidrule{5-5}
\cmidrule(l){6-7}

&
\textcolor{jevNavy}{\textbf{$E_i$}}
&
\textcolor{jevRed}{\textbf{$E_{\pi(i)}$}}
&
\textcolor{jevRed}{\textbf{$\mathcal{R}(E_i)$}}
&
\textcolor{jevOrange}{\textbf{$\Delta_{\min}$}}
&
\textcolor{jevPurple}{\textbf{$\mathrm{NLL}(E_i)$}}
&
\textcolor{jevPurple}{\textbf{$\overline{\mathrm{NLL}}$}}
\\

\midrule

\rowcolor{jevRef}
\multicolumn{7}{@{}l@{}}{
  \textbf{Reference}
}
\\

Baseline
& 0.786 $\pm$ 0.012
& 0.786 $\pm$ 0.012
& \bfseries 0.814 $\pm$ 0.019
& $--$
& 0.463
& \bfseries 0.461
\\

\rowcolor{jevExternal}
\multicolumn{7}{@{}l@{}}{
  \textcolor{jevNavy}{\textbf{External reader and simple integrations}}
}
\\

Jev
& 0.929 $\pm$ 0.000
& 0.681 $\pm$ 0.000
& 0.640 $\pm$ 0.000
& -0.174
& 0.261
& 1.012
\\

Unweighted sum
& 0.922 $\pm$ 0.002
& 0.796 $\pm$ 0.006
& 0.743 $\pm$ 0.000
& -0.071
& 0.275
& 0.990
\\

Abstention fallback
& \bfseries 0.940 $\pm$ 0.005
& 0.789 $\pm$ 0.009
& 0.664 $\pm$ 0.024
& -0.150
& 0.241
& 0.773
\\

\rowcolor{jevRepair}
\multicolumn{7}{@{}l@{}}{
  \textcolor{jevGreen}{\textbf{Repair (ours)}}
}
\\

{Jev + \dref}
&
0.901 $\pm$ 0.011
&
\bfseries{0.802} $\pm$ 0.008
&
{0.752} $\pm$ 0.017
&
\bfseries{-0.061}
&
\bfseries{0.211}
&
{0.531}
\\

\bottomrule

\end{tabularx}
\end{table*}

\subsection{Robustness and generalization}\label{sec:exp-robust}

Finally, we test whether \dref\ reduces evidence sensitivity while retaining reference-evidence accuracy.
Figure~\ref{fig:dref_scatter} reports corruption sensitivity,
\[
S_{\mathrm{corr}}
=
\frac{1}{2}\!\left[
A(E_i)-A(E_{\pi(i)})
+
A(E_i^{\mathrm{bare}})-A(\mathcal{R}(E_i^{\mathrm{bare}}))
\right],
\]
the mean accuracy drop under same-label swapping and reversed-direction evidence, where
$E_i^{\mathrm{bare}}$ is the matched same-direction control and
$\mathcal{R}(E_i^{\mathrm{bare}})$ reverses its decision direction.
Across the six forced-choice API readers, \dref\ reduces sensitivity by
3.0--4.9 points (mean 4.15) for a 0.5--1.0-point reduction in
reference-evidence accuracy (mean 0.84); only 0.42 points of the mean
sensitivity reduction is explained mechanically by this accuracy change.
Jev shows a larger shift (12.57 points in sensitivity for 2.78 points in
reference accuracy), although its abstention behavior makes the displacement
not directly comparable with the forced-choice readers.

\paragraph{Backbones and external readers.}
Across twelve backbones from four architecture families and 2B--72B parameters,
\dref\ retains positive gains on eleven of twelve while keeping the worst
corruption loss within 1.2 points of the base
(Table~\ref{tab:dref-backbones}).
Qwen3-VL-2B is the exception: zero agreement trust rejects its large aligned
gain and returns to the base, while a similarly sized Qwen3.5-2B retains its
gain, showing that the trust decision is not determined by model size alone.
For Jev, \dref\ gives up 2.8 reference-evidence points but substantially
improves both intervention robustness and NLL
(Table~\ref{tab:jev}).

\paragraph{Corruption and adversarial retrieval.}
Across all corruption families and rates, alignment alone can amplify
directional failures, whereas relevance and agreement suppress complementary
failure modes; the full repair remains within one point of the no-evidence
base.
Under system-specific adversarial passage selection, \dref\ loses
3.4--4.0 points below its no-evidence accuracy, compared with
7.1--15.4 points for the six search agents.

\section{Conclusion}\label{sec:conclusion}\label{sec:limitations}

Retrieval gain does not necessarily imply claim-specific evidence use. We introduced \gm to separate retrieval gain from evidence gain and showed that apparent gains can persist through label transfer, fusion shift, source style, and evidence availability. We further introduced \dref, which keeps the base predictor frozen, aligns the evidence residual, and controls its contribution through relevance- and agreement-based trust. Across datasets, retrieval settings, model families, and closed external readers, \dref preserves useful evidence gains while limiting harmful updates under unreliable retrieval. Together, \gm provides a framework for auditing what drives retrieval gains and repairing how retrieved evidence shapes multimodal predictions.

\clearpage

\section*{Reproducibility statement}
The anonymised supplementary materials contain the implementation, the results for every open-model table, per-row predictions, the closed readers' frozen responses, and manifests of the environment, declared constants and input artifacts. Feature extraction is the only step that needs a GPU; everything after it is deterministic and can be re-run on CPU from the frozen feature caches. The materials give the commands, required files, and recorded hashes.

Google Cloud Vision (\texttt{WEB\_DETECTION}) is a live provenance source, and therefore its evidence is reproducible only from our frozen snapshot, not by re-querying. The external reader and the seven frontier readers in Section~\ref{sec:exp-robust} are closed APIs.

\subsection*{AI use statement}
In this work, we used generative AI tools as assistive tools for implementing comparison methods, processing datasets, and providing feedback on experimental design and the interpretation of results. The authors proposed the research questions and hypotheses, formulated the conceptual framework and methodology, designed and selected the final experiments, produced and analysed the experimental results, and determined the claims and conclusions reported in the paper. Generative AI was not used to formulate mathematical claims, provide proofs, or write proofs. Generating synthetic datasets, translation, and qualitative or thematic data analysis are not applicable to this work.

We additionally used generative AI tools to identify and examine relevant literature, search for information, edit code, modify scientific figures, and edit or rephrase author-written text for clarity and readability. We reviewed all AI-assisted work. LLM-assisted code was read, executed, and tested by one author, and all reported experimental results were obtained by running the resulting code and checked by the authors. Data-processing scripts written with LLM assistance were checked against the raw data, and AI-assisted figures were checked against the experimental results. Prior work surfaced through LLM-assisted search was located, read, and verified against the original publications. AI-assisted edits to the manuscript were checked against the authors' intended meaning and the proposed methods, results, and claims.

We take responsibility for the final content of this work, including text, claims, and artifacts produced with the aid of generative AI.

\nocite{asai2024selfrag,bai2025qwen3,bhattarai2021explainable,chen2022cross,chen2025research,croce2020gan,dai2023instructblip,guo2020future,guu2020realm,jin2025searchr1,khattar2019mvae,kim2014convolutional,linmei2019heterogeneous,lipton2018detecting,liu2023visual,ma2016detecting,minaee2021deep,ngueajio2025decoding,sachan2019revisiting,schmid2025impact,shi2023multiview,song2025r1searcher,su2020motivations,thorson2010credibility,vannooten2025jump,wang2018eann,wu2023uncovering,wu2024fake,yang2016hierarchical,yang2023rumor,zhang2026bimind,zheng2025deepresearcher,zhou2020similarity}
\bibliography{iclr2027_conference}
\bibliographystyle{iclr2027_conference}
\end{document}